\pdfoutput=1
\documentclass[a4paper,UKenglish,cleveref, autoref, thm-restate]{lipics-v2021}

\usepackage{amsmath}
\usepackage{amsthm}

\makeatletter

\newcommand{\lyxmathsym}[1]{\ifmmode\begingroup\def\b@ld{bold}
  \text{\ifx\math@version\b@ld\bfseries\fi#1}\endgroup\else#1\fi}

\providecommand{\tabularnewline}{\\}

\theoremstyle{plain}
\newtheorem{thm}{\protect\theoremname}
\theoremstyle{definition}
\newtheorem{defn}[thm]{\protect\definitionname}
\theoremstyle{plain}
\newtheorem{prop}[thm]{\protect\propositionname}
\theoremstyle{remark}
\newtheorem{rem}[thm]{\protect\remarkname}
\theoremstyle{definition}
\theoremstyle{plain}
\newtheorem{lem}[thm]{\protect\lemmaname}

\hideLIPIcs

\title{Tractability of Multi-Scale Mereological Relations} 

\titlerunning{Tractability of Multi-Scale Mereological Relations} 
\author{Quentin Cohen-Solal}{LAMSADE, Universit\'e Paris Dauphine--PSL, CNRS, Paris, France}{}{}{}
\authorrunning{Q. Cohen-Solal}
\Copyright{Quentin Cohen-Solal}

\ccsdesc[500]{Computing methodologies~Spatial and physical reasoning} 

\keywords{Qualitative Reasoning, Spatial Reasoning, Multi-Scale Reasoning, Multi-Algebra} 

\category{} 

\relatedversion{} 

\nolinenumbers

\makeatother

\providecommand{\definitionname}{Definition}

\providecommand{\lemmaname}{Lemma}
\providecommand{\propositionname}{Proposition}
\providecommand{\remarkname}{Remark}
\providecommand{\theoremname}{Theorem}

\begin{document}
\maketitle%
\noindent\begin{minipage}[t]{1\columnwidth}%
\global\long\def\R{\mathfrak{R}}%
\global\long\def\NP{\mathrm{NP}}%
\global\long\def\hier{\mathfrak{h}}%
\global\long\def\E{\mathtt{E}}%
\global\long\def\S{\mathcal{S}}%
\global\long\def\ca{\mathfrak{C}}%
\global\long\def\U{\mathcal{U}}%
\global\long\def\T{\mathcal{T}}%
\global\long\def\TS{\mathfrak{T}}%
\global\long\def\P{\mathcal{P}}%
\global\long\def\Nrcc{\mathcal{N}}%
\global\long\def\NPrcc{\mathcal{NP}_{8}}%
\global\long\def\Prcc{\mathcal{P}_{8}}%
\global\long\def\A{\mathcal{A}}%
\global\long\def\F{\mathcal{F}}%
\global\long\def\B{\mathcal{B}}%
\global\long\def\Base{\boldsymbol{\mathcal{B}}}%
\global\long\def\cbase{\widehat{\Base}}%
\global\long\def\a#1{\mathrm{a}_{#1}}%
\global\long\def\PA{\mathrm{PA}}%
\global\long\def\IA{\mathrm{IA}}%
\global\long\def\HH{\mathcal{H}_{8}}%
\global\long\def\CH{\mathcal{C}_{8}}%
\global\long\def\QH{\mathcal{Q}_{8}}%
\global\long\def\ERA{\mathrm{ERA}}%
\global\long\def\GRCCF{\mathrm{GRCC}_{5}}%
\global\long\def\GRCCFA{\mathrm{GRCA}_{5}}%
\global\long\def\RCCF{\mathrm{RCC}_{5}}%
\global\long\def\RCCAF{\mathrm{RCA}_{5}}%
\global\long\def\RCCH{\mathrm{RCC}_{8}}%
\global\long\def\RCCAH{\mathrm{RCA}_{8}}%
\global\long\def\TRCCHt{\mathrm{T\RCCH^{s}}}%
\global\long\def\TRCCHsv{\mathrm{T\RCCH^{s,n}}}%
\global\long\def\TRCCHsd{\mathrm{T\RCCH^{s,d}}}%
\global\long\def\RCCHc{\mathcal{C}_{\RCCH}}%
\global\long\def\RCCHmax{\mathcal{S}_{\RCCH}}%
\global\long\def\ERAc{\mathcal{C}_{\ERA}}%
\global\long\def\ERAmax{\mathcal{S}_{\ERA}}%
\global\long\def\PAc{\mathcal{C}_{\PA}}%
\global\long\def\PAmax{\mathcal{S}_{\PA}}%
\global\long\def\IAc{\mathcal{C}_{\IA}}%
\global\long\def\IAmax{\mathcal{S}_{\IA}}%
\global\long\def\pp{{\scriptstyle \bigtriangleup}}%
\global\long\def\ppi{{\scriptstyle \bigtriangledown}}%
\global\long\def\tp{\overset{{\scriptstyle \bigtriangleup}}{{\scriptstyle \bigtriangledown}}}%
\global\long\def\rb{b}%
\global\long\def\rpb{\cdot b}%
\global\long\def\rbp{b\cdot}%
\global\long\def\rpbp{<}%
\global\long\def\rs{s}%
\global\long\def\rps{\cdot s}%
\global\long\def\rf{f}%
\global\long\def\rpf{\cdot f}%
\global\long\def\ro{o}%
\global\long\def\rm{m}%
\global\long\def\rd{d}%
\global\long\def\rpd{\cdot d}%
\global\long\def\re{e}%
\global\long\def\rpe{=}%
\global\long\def\rdi{\bar{d}}%
\global\long\def\rpdi{\cdot\bar{d}}%
\global\long\def\roi{\bar{o}}%
\global\long\def\rmi{\bar{m}}%
\global\long\def\rsi{\bar{s}}%
\global\long\def\rpsi{\cdot\bar{s}}%
\global\long\def\rfi{\bar{f}}%
\global\long\def\rpfi{\cdot\bar{f}}%
\global\long\def\rbi{\bar{b}}%
\global\long\def\rpbi{\cdot\bar{b}}%
\global\long\def\rbip{\bar{b}\cdot}%
\global\long\def\rpbip{>}%
\global\long\def\conv{\mathop{\Rsh}}%
\global\long\def\upconv{\mathop{\uparrow}}%
\global\long\def\downconv{\mathop{\downarrow}}%
\global\long\def\convde#1{{_{#1}\Rsh}}%
\global\long\def\c{\mathrm{C}}%
\global\long\def\dr{\mathrm{DR}}%
\global\long\def\pp{\mathrm{PP}}%
\global\long\def\o{\mathrm{O}}%
\global\long\def\p{\mathrm{P}}%
\global\long\def\dc{\mathrm{DC}}%
\global\long\def\ec{\mathrm{EC}}%
\global\long\def\po{\mathrm{PO}}%
\global\long\def\tpp{\mathrm{TPP}}%
\global\long\def\ntpp{\mathrm{NTPP}}%
\global\long\def\tppi{\mathrm{\overline{TPP}}}%
\global\long\def\ppi{\mathrm{\overline{PP}}}%
\global\long\def\ntppi{\mathrm{\overline{NTPP}}}%
\global\long\def\eq{\mathrm{EQ}}%
\global\long\def\convinv{\{\Rsh^{-1}\}}%
\global\long\def\inv#1{\overline{#1}}%
\global\long\def\contrainte#1#2#3{#1\mathrel{#2}#3}%
\global\long\def\and{\thinspace\wedge\thinspace}%
\global\long\def\ou{\thinspace\vee\thinspace}%
\global\long\def\liste#1#2{\left\{  #1\,|\,#2\right\}  }%
\global\long\def\TRCCHvcp{\mathrm{T\RCCH^{n}}[\eq\nleftrightarrow\ntpp]}%
\global\long\def\TRCCHdcp{\mathrm{T\RCCH^{d}}[\eq\nleftarrow\ntpp]}%
\global\long\def\Sntpp{\S^{{\scriptscriptstyle \ntpp\Rightarrow\tpp}}}%
\global\long\def\Sntpppo{\S^{{\scriptscriptstyle \ntpp\Rightarrow\po}}}%
\global\long\def\Qntpp{\mathcal{Q}_{8}^{{\scriptscriptstyle \ntpp\Rightarrow\tpp}}}%
\global\long\def\Qntpppo{\mathcal{Q}_{8}^{{\scriptscriptstyle \ntpp\Rightarrow\po}}}%
\global\long\def\Hntpp{\HH^{{\scriptscriptstyle \ntpp\Rightarrow\tpp}}}%
\global\long\def\Hntpppo{\HH^{{\scriptscriptstyle \ntpp\Rightarrow\po}}}%
\global\long\def\vois{\mathop{\updownarrow}}%
\global\long\def\implique{\,\implies\,}%
\global\long\def\cquatre#1#2#3#4{(#1,#2,#3,#4)}%
\global\long\def\cdeux#1#2{\left(#1,#2,\right)}%
\global\long\def\ctrois#1#2#3{\left(#1,#2,#3\right)}%
\global\long\def\liste#1#2{\left\{  #1\,|\,#2\right\}  }%
\global\long\def\icclo{\mathord{\scomp\sinter}\text{-closed}}%
\global\long\def\STC{\mathrm{STC}}%
\global\long\def\STA{\mathrm{STA}}%
\global\long\def\cconv{\mathop{\Rsh}}%
\global\long\def\PAs{\mathcal{S}_{\PA}}%
\global\long\def\RCAH{\mathrm{\RCA_{8}}}%
\global\long\def\RCAHs{\mathcal{S}_{\RCAH}}%
\global\long\def\RCAHc{\mathcal{C}_{\RCAH}}%
\global\long\def\RCA{\mathrm{RCA}}%
\global\long\def\atome{\in}%
\global\long\def\Cl#1{\mathfrak{C}\left(#1\right)}%
\global\long\def\sep{\quad}%
\global\long\def\minisep{\ }%
\global\long\def\et{\,\wedge\,}%
\global\long\def\ou{\,\vee\,}%
\global\long\def\Aa{\mathcal{A}}%
\global\long\def\id{\mathrm{id}}%
\global\long\def\comp{\circ}%
\global\long\def\vide{\varnothing}%
\global\long\def\sinter{\cap}%
\global\long\def\sinter{\cap}%
\global\long\def\svide{\varnothing}%
\global\long\def\sinv#1{\overline{#1}}%
\global\long\def\sbigunion{\bigcup}%
\global\long\def\sunion{\cup}%
\global\long\def\acompl#1{#1^{c}}%
\global\long\def\scomp{\comp}%
\global\long\def\avide{\vide}%
\global\long\def\ainter{\cap}%
\global\long\def\aunion{\cup}%
\global\long\def\aeq{\mathrm{e}}%
\global\long\def\Ba{\B}%
\global\long\def\acomp{\scomp}%
\global\long\def\ainv#1{\inv{#1}}%
\global\long\def\I{\varphi}%
\global\long\def\indexes{\left\{  1,\ldots,m\right\}  }%
\global\long\def\base{\B}%
\global\long\def\union{\cup}%
\global\long\def\inter{\cap}%
\global\long\def\upconv{\mathop{\uparrow}}%
\global\long\def\downconv{\mathop{\downarrow}}%

\global\long\def\Simpl#1#2{\mathcal{S}_{#1\implies#2}}%
\global\long\def\HF{\mathcal{H}_{5}}%
\global\long\def\J{\left\{  1,\ldots,m\right\}  }%

\global\long\def\repr{\mathfrak{g}^{-1}}%
\global\long\def\gran{\mathfrak{g}}%
\global\long\def\liste#1#2{\left\{  #1\ |\ #2\right\}  }%

\global\long\def\Q{\mathbb{Q}}%
\global\long\def\pc{\mathrm{PC}}%
\global\long\def\pa{\mathrm{PA}}%
\global\long\def\gpa{\mathrm{GPA}}%
\global\long\def\D{\mathcal{D}}%
\global\long\def\G{\mathcal{G}}%

\global\long\def\J{\left\{  0,\ldots,m-1\right\}  }%

\global\long\def\Urgpc{\Q}%

\global\long\def\rmgpc{\mathrm{GPC}_{\Q}^{m}}%

\global\long\def\rmgic{\mathrm{GIC}_{\Q}^{m}}%

\global\long\def\rgpc{\mathrm{GPC}_{\Q}}%
\global\long\def\rgic{\mathrm{GIC}_{\Q}}%
\global\long\def\E{\mathtt{E}}%
\global\long\def\i{\mathfrak{i}}%
\global\long\def\S{\mathcal{S}}%
\global\long\def\upconv{\uparrow}%
\global\long\def\downconv{\downarrow}%
\global\long\def\inter{\mathbin{\cap}}%
\global\long\def\Repr{\mathfrak{G}}%
\global\long\def\Int{\mathcal{I}}%
\end{minipage}


\begin{abstract}
In this paper, we formalize multi-scale mereological relations and
study the tractability of the satisfiability decision for qualitative
constraint networks based on such relations.
\end{abstract}

\section{Introduction}

Qualitative spatial reasoning~\cite{ligozat2013qualitative} provides
an abstraction framework for representing and manipulating spatial
information without relying on precise numerical data. Among the most
widely studied formalisms, the RCC family of calculi~\cite{randell1992spatial}
offers a principled way to describe topological and mereological relations
between regions. While the mereological fragment $\RCCF$ has been
extensively investigated at a single scale (a complete tractability
classification has been established~\cite{jonsson1997research}),
many real-world applications---such as hierarchical spatial planning,
multi-resolution mapping, and qualitative perception---require reasoning
simultaneously across several spatial scales~\cite{li2007qualitative}.
Yet, multi-scale variants of $\RCCF$ have remained largely unexplored,
in particular from a computational perspective. In addition, adding
scales within a formalism is not a trivial extension. For example,
adding scales in the context of point algebra, the simplest spatial
formalism, whose satisfiability decision problem is polynomial, renders
it NP-complete (if the scales are not totally ordered by precision)~\cite{cohen2017cadre}.
Thus, what about the complexity of the tractable fragments of mono-scale
RCC5 in the multi-scale setting?

This paper introduces a general framework for qualitative reasoning
over multi-scale mereological relations based on $\RCCF$. We formalize
the multi-scale mereological relations, define the corresponding constraint-propagation
mechanisms, and study the computational properties of the associated
satisfiability problem. Our main contribution is the identification
of a unique, large, and maximal tractable fragment that contains all
basic relations. More precisely, we show that the unique maximal tractable
subclass of $\RCCF$ containing all basic relations remains tractable
when considering multiple scales. This sharply contrasts with the
multi-scale point algebra, whose complexity jumps to NP-complete.

We begin by presenting the background of this article, recalling the
context of qualitative reasoning (Section\ \ref{subsec:Qualitative-Formalisms},),
the case of the $\RCCF$ formalism (Section~\ref{subsec:RCC5}),
the context of multi-scale reasoning (Section~\ref{subsec:Multi-Scale-Reasoning}),
and the formal framework of multi-algebras (Section~\ref{subsec:Multi-Algebras}),
which generalizes the multi-scale framework and provides constraints
propagation tools and general theoretical tractability results. We
also present the multi-scale framework in the context of multi-algebras
in more detail (Section~\ref{subsec:Multi-algebra-of-Multi-Scales}). 

We then present our contributions. We first formalize reasoning on
multi-scale mereological relations (Section~\ref{subsec:Multi-Scale-Mereological-Relatio}).
We then identify structural properties that allow the application
of the general tractability results of the multi-algebra framework
(Section~\ref{subsec:Stronger-Properties-for}). We prove that these
properties hold in the multi-scale mereological setting (Section~\ref{subsec:Properties-of-GRCC5}),
and finally derive tractable fragments from them (Section~\ref{subsec:Tractable-Subclasses-of})..

\section{Background}

In this section, we recall the formal context of this article.

\subsection{Qualitative Formalisms }\label{subsec:Qualitative-Formalisms}

We begin by reviewing the foundations of qualitative reasoning.

Qualitative formalisms are based on a non-associative relation algebra~\cite{ligozat2013qualitative}
used to describe specific entities belonging to a set called the universe,
denoted $\U$.
\begin{thm}
\cite{maddux1982some,hirsch2002relation}\label{def:algebre-non-associative}
A non-associative relation algebra is a tuple $(\Aa,\aunion,\acompl{},\avide,\Ba,\acomp,\ainv{\cdot},\aeq)$
such that $(\Aa,\aunion,\acompl{},\avide,\Ba)$ is a boolean algebra
and that the following properties are satisfied for all $x,y,z\in\Aa$,
with $x\ainter y=\acompl{(\acompl x\aunion\acompl y)}$ : 
\begin{align*}
\begin{aligned}\ainv{\ainv x} & =x\\
\ainv{(x\aunion y)} & =\ainv x\aunion\ainv y\\
\ainv{(x\acomp y)} & =\ainv y\acomp\ainv x
\end{aligned}
 &  & \begin{gathered}\aeq\acomp x=x\acomp\aeq=x\\
x\acomp(y\aunion z)=x\acomp y\aunion x\acomp z\\
(x\acomp y)\ainter\ainv z=\avide\iff(y\acomp z)\ainter\ainv x=\avide
\end{gathered}
\end{align*}
\end{thm}

Every relation of an algebra $\A$ can be decomposed into a unique
union of special relations, called basic relations. Any relation is
thus a union of some of these basic relations. The sets of basic relations
are denoted $\Base$, the universal relations (i.e. the union of all
basic relations) by $\B$, and the empty relations by $\vide$. Qualitative
formalisms are also composed of a specific interpretation function
$\varphi$ associating with each relation of $\A$ a relation over
$\U$~\cite{ligozat2013qualitative}.

The relation operators of relation algebras are the union $\cup$,
the intersection $\cap$, the converse $\inv{\cdot}$, and the composition
$\comp$. These operators allow standard qualitative inferences, such
as $\contrainte xry\implies\contrainte y{\inv r}x$, $\contrainte xry\et\contrainte x{r\lyxmathsym{\textquoteright}}y\implies\contrainte x{(r\cap r\lyxmathsym{\textquoteright})}y$,
and $\contrainte xry\et\contrainte y{r\lyxmathsym{\textquoteright}}z\implies\contrainte x{(r\comp r\lyxmathsym{\textquoteright})}z$,
with $r,r\lyxmathsym{\textquoteright}\in\A$ and $x,y,z\in\U$ (i.e.
$x,y,z$ being variables). The abstract composition $\comp$ is often
the \emph{weak composition}: $r\comp r'=\bigcup\liste{b\in\Base}{\varphi\left(b\right)\cap\left(\varphi\left(r\right)\comp\varphi\left(r'\right)\right)\neq\vide}$
with $r,r'\in\A$.

Descriptions are formalized as qualitative constraint networks, i.e.
conjunctions of relations between variables. Satisfiability for qualitative
constraint networks is often NP-complete.

Several tractable subsets of qualitative formalisms have however been
identified~\cite{ligozat2013qualitative}. For such subsets, satisfiability
is typically decidable in polynomial time by enforcing algebraic closure
(path consistency).

\subsection{$\protect\RCCF$}\label{subsec:RCC5}

We now present the basic $\RCCF$ formalism~\cite{randell1992spatial,li2003region,ligozat2013qualitative}
, which allows reasoning about mereological relations between sets,
such as regions.

The algebra $\A$ of $\RCCF$ is denoted by $\RCCAF$. The universe
$\U$ is a set of particular subsets of the spatial domain $\D$,
for instance the set of regions of $\mathbb{R}^{n}$. The $5$ basic
relations of $\RCCF$ are: $\dr$ (disjoint), $\po$ (partially overlapping),
$\eq$ (equal), $\pp$ (proper part), and its converse $\ppi$. They
are defined in Table~\ref{tab:def-relations-rcc8}. 

For example, the composition of relations $\pp\cup\eq$ and $\pp$
is the relation $\pp$. The composition of basic relations is described
in a so-called \emph{composition table}~\cite{li2003region}.

\begin{table}
\begin{centering}
\begin{tabular}{|c|c|}
\hline 
Relation & Definition\tabularnewline
\hline 
\hline 
$\contrainte x{\dr}y$ & $x\cap y=\vide$\tabularnewline
\hline 
$\contrainte x{\pp}y$ & $x\subset y$\tabularnewline
\hline 
$\contrainte x{\ppi}y$ & $x\supset y$\tabularnewline
\hline 
$\contrainte x{\eq}y$ & $x=y$\tabularnewline
\hline 
$\contrainte x{\po}y$ & $\exists a,b,c\quad a\in x,a\notin y,b\in x\cap y,c\notin x,c\in y$\tabularnewline
\hline 
\end{tabular}
\par\end{centering}
\caption{Definitions of $\protect\RCCF$ relations\emph{ between two sets $x$
and $y$}.}\label{tab:def-relations-rcc8}
\end{table}

A qualitative constraint network over $\RCCF$ is for example: $\contrainte x{\dr\cup\po}y\and\contrainte z{\pp\cup\ppi\cup\eq}y$,
which means that $x\nsubseteq y$ and $x\nsupseteq y$ and either
$z\subseteq y$ or $z\supseteq y$. For qualitative constraint networks
whose relations belong to $\RCCAF$, the satisfiability decision is
$\NP$-complete~\cite{jonsson1997research}. However, all tractable
fragments have been identified, which consist of restricting the constraint
network relations to a particular subset of $\RCCAF$. These subsets
are denoted $\HF=R_{5}^{28}$, $R_{5}^{20}$, $R_{5}^{17}$, and $R_{5}^{14}$~\cite{jonsson1997research}.
$\HF=\liste{r\in\A}{\pp\subseteq r\and\ppi\subseteq r\implies\po\subseteq r~}$
is the only maximal tractable subset of relations containing all basic
relations. It is important to note that applying the \emph{algebraic
closure} on $\HF$, which is a polynomial reasoning operator on networks
(based on the algebra operators), decides satisfiability~\cite{renz1999maximal}.
$\HF$ is associated to a particular \textsl{refinement} denoted $h_{\HF}$
. A refinement $h$ is a function from $\S\subseteq\A$ to $\S'\subseteq\A$
satisfying $h\left(r\right)\subseteq r$ for all $r\in\S$. $h_{\HF}$
is defined by: $h_{\HF}\left(r\right)=\begin{cases}
\dr & \text{if }\dr\subseteq r\\
\po & \text{otherwise if }\po\subseteq r\\
\pp & \text{otherwise if }\pp\subseteq r\\
\ppi & \text{otherwise if }\ppi\subseteq r\\
\eq & \text{otherwise}
\end{cases}$ .

\subsection{Multi-Scale Reasoning}\label{subsec:Multi-Scale-Reasoning}

In this section, we recall the foundations of multi-scale qualitative
reasoning.

A scale, also called spatial granularity or resolution, has been modelled
in several ways~\cite{li2007qualitative}, most often as a partition
of space.

Scales are partially ordered by a precision relation $\prec$. A scale
$g_{1}$ is more precise than a scale $g_{2}$ if all its elements,
called granules, are included in granules of $g_{2}$. Formally, $g_{1}\prec g_{2}$
if and only if for all $e_{1}\in g_{1}$, there exists $e_{2}\in g_{2}$
such that $e_{1}\subseteq e_{2}$. In this case, $g_{1}$ is said
to be finer, and $g_{2}$ coarser.

In multi-scale reasoning, an entity of the universe $\mathcal{U}$
is represented at a granularity $g$ by an object constructed from
the granules of $g$, yielding a coarse representation.

Several constructions are possible. In the spatial setting, and in
particular in $\RCCH$, regions may be represented using upper and
lower approximations induced by the scale granules~\cite{li2007qualitative}.
In this setting, each entity has two scale-dependent representations.
The relation at a given scale is therefore a quartet of relations
defined between the lower and upper approximations. This is more general
than the standard multi-scale setting considered in this paper, where
only the upper approximation is used. In that case, each entity has
a single representation at each scale, and consequently there is only
one relation per scale between the corresponding representations.

The basic tools of multi-scale reasoning are the conversion operators:
\begin{itemize}
\item the upward conversion $\upconv$, which maps a relation to a coarser
scale, and
\item the downward conversion $\downconv$, which maps a relation to a finer
scale.
\end{itemize}
Conversion operators capture the possible changes of relations induced
by a change of granularity. For example, if a set $x$ is a distinct
proper part of $y$ at a given granularity, when viewed at a coarser
granularity the relation may change; it may even collapse to equality
if the two sets become indistinguishable. Thus, the upward conversion
of the relation $\pp$ includes $\eq$. Conversion operators for $\RCCH$
have been proposed~\cite{euzenat2001granularity,li2007qualitative}. 

See also the theory of multi-scale time reasoning~\cite{fisher2005handbook}. 

\subsection{Multi-Algebras}\label{subsec:Multi-Algebras}

We now recall the formal framework of multi-algebras, which in particular
generalizes the multi-scale framework and provides several formal
tools for constraint propagation and for studying and identifying
tractable fragments in the various contexts it encompasses.

A multi-algebra defines the structure of a form of combination of
qualitative formalisms. A relation in this context is a sequence of
classical relations. In the multi-scale setting, each element of the
sequence corresponds to a different scale.
\begin{defn}
\cite{cohen2026deciding} A \emph{multi-algebra} $\A$ is a Cartesian
product of $m$ non-associative algebras $\{\A_{i}\}_{i=0}^{m-1}$
(with $m\in\mathbb{N}$), equipped with $m(m-1)$ \textsl{projection
operators} $\conv_{i}^{j}\A_{i}\to\A_{j}$ (for all distinct $i,j\in\J$),
i.e. functions satisfying:
\begin{itemize}
\item $\forall r,r'\in\A_{i}\sep\cconv_{i}^{j}(r\sunion r')=\cconv_{i}^{j}r\sunion\cconv_{i}^{j}r'$.
\item $\forall r\in\A_{i}\sep\cconv_{i}^{j}\sinv r=\sinv{\cconv_{i}^{j}r}$
.
\end{itemize}
\end{defn}

All multi-algebras have operators on their relations, namely \emph{intersection},
\emph{union}, \emph{converse}, and \emph{composition}, which are defined
componentwise. For example, the intersection of $R$ and $R'$, $R\cap R'$,
is defined by $\left(R\cap R'\right)_{i}=R_{i}\cap R_{i}'$ for all
$i\in\J$-. 

When equipped with an appropriate semantics, i.e. a specific interpretation
function $\varphi$ for their ``product'' relations, multi-algebras
constitute \textit{sequential qualitative formalisms}~\cite{cohen2026deciding}. 

In the context of multi-algebras, descriptions are \emph{(qualitative
constraint) network}s. A network over a multi-algebra $\A$ is a set
of variables $\E$ and a function $N$ associating with each pair
of variables $(x,y)\in\E^{2}$ such that $x\neq y$ a relation of
$\A$ and satisfying $N(x,y)=\inv{N(y,x)}$ for all distinct $x,y\in\E$.
A single constraint network whose relations are sequences of relations,
i.e. relations of a multi-algebra can thus represent a sequence of
classical constraint networks. The relation $N(x,y)$ is denoted more
succinctly by $N^{xy}$. Sometimes, it is useful to refer to the ``subnetwork''
associated with the index $i\in\J$ of a network $N$. This subnetwork
is denoted $N_{i}$ and is defined by $\left(N_{i}\right)^{xy}=\left(N^{xy}\right)_{i}$
for all distinct $x,y\in\E$. When $N$ is a multi-scale description,
$N_{i}$ describes the relations at the granularity $g_{i}$. Similarly,
the set $\liste{R_{i}}{R\in\S}$, with $\S\subseteq\A$, is denoted
$\S_{i}$, and corresponds to the subset of relations in $N_{i}$.
$\Base_{i}$ is the set of basic relations of $\A_{i}$. $\Base$
is defined by $\Base_{0}\times\cdots\times\Base_{m-1}$. A network
$N$ is \emph{over} a relation subset $\S\subseteq\A$ if for all
distinct $x,y\in\E$, $N^{xy}\in\S$. A \emph{scenario} is a network
over $\Base$.

A relation $R$ \emph{refines} a relation $R'$ if $R_{i}\subseteq R'_{i}$
for all $i\in\I$. More generally, $N$ \emph{refines} $N'$, which
is denoted $N\subseteq N'$, if for all distinct $x,y\in\E$, $N^{xy}\subseteq\left(N'\right)^{xy}$.
We denote $B\in R$ if and only if $B\subseteq R$ and $B$ is basic. 

A network $N$ is said \emph{$\comp$-closed} if it is closed under
composition, i.e. for all distinct $x,y,z\in\E$, $N^{xz}\subseteq N^{xy}\comp N^{yz}$.
A network $N$ is called \emph{algebraically closed} if it is \emph{$\comp$-closed},
and if each of its relations $N^{xy}$ is closed under projection,
i.e. for all distinct $i,j\in\I$, $N_{j}^{xy}\subseteq\conv{}_{i}^{j}N_{i}^{xy}$.

To propagate information, i.e., interdependencies, within a relation
of a multi-algebra, the \emph{projection closure} operator is used.
The projection closure of $R\in\A$, denoted by $\cconv R$, is obtained
from $R$ by iteratively replacing each $R_{j}$ by $R_{j}\sinter(\conv_{i}^{j}R_{i})$
for all distinct $i,j\in\indexes$ until a fixed point is reached. 

This operator refines relations by removing classic basic relations
which are impossible to satisfy. In the context of multi-scale relations
with $g_{1}\prec g_{2}$, projection closure enforces consistency
from granularity change. For example, projection closure of $\left(\pp\union\ppi,\eq\union\dr\right)$
is $\left(\pp\union\ppi,\eq\right)$. Indeed, if two sets are disjoint
at a coarser granularity, then they remain disjoint at any finer granularity.
Equivalently, if they are not disjoint at a finer granularity, they
cannot be disjoint at a coarser granularity. Projection closure removes
such impossibilities. Relations that are closed under projection,
i.e. satisfying $\conv\left(R\right)=R$, are said \emph{$\conv$-closed}.
Remark that projection closure can be seen as a kind of arc-consistency.

The \emph{algebraic closure} is the reasoning operator on networks.
Let $n$ be the number of variables and $p$ the number of directed
nontrivial projections between the $m$ slices. A worklist implementation
takes $\mathcal{O}(mn^{3}+pn^{2})$ time when each slice has a bounded
number of atoms and the operations on individual slices take constant time.
Indeed, each slice of a constraint can lose only a constant number
of atoms. Each change triggers $\mathcal{O}(n)$ composition updates
within that slice and one projection update per outgoing nontrivial
projection. The initial updates have the same bound. In the general
multi-scale setting, $p$ can be $\mathcal{O}(m^{2})$.
Algebraic closure applies
the operators of the multi-algebra, and thus propagates information
within the network by making inferences, which refines relations.
For networks which represent multi-scale descriptions, the algebraic
closure propagates information at each granularity and between the
different granularities. Algebraic closure closes networks under composition
and under projection:
\begin{defn}
\label{def:algebraic-cloture}Let $N$ be a network over a multi-algebra.
The \emph{algebraic closure of $N$} is the (algebraically closed)
network obtained by applying the following operations: 
\[
\begin{array}{c}
N^{xz}\leftarrow\cconv N^{xz}\\
N^{xz}\leftarrow N^{xz}\sinter(N^{xy}\scomp N^{yz})
\end{array}
\]
The first update applies to every pair of distinct variables $x,z\in\E$.
The second applies to every triple of distinct variables $x,y,z\in\E$.
Updates continue until a fixed point is reached.
\end{defn}

From the semantics of sequential formalisms follows the definition
of satisfiability for networks, namely that the relations of the constraint
network are satisfied: 
\begin{defn}
\label{def:coherence_multi-reseau}Let $\F=(\A,\U,\I)$ be a sequential
formalism and $N$ be a network over $\A$.

A family $\{u_{x}\}_{x\in\mathtt{E}}$ is called \emph{solution} of
$N$ (for $\F$) if it satisfies $(u_{x},u_{y})\in\I(N^{xy})$, for
all distinct $x,y\in\E$.

The network $N$ is said \emph{satisfiable} (or \emph{consistent})
(for $\F$) if there exists a solution of $N$ (for $\F$) .
\end{defn}

A relation $R$ is \emph{trivially unsatisfiable} if there exists
$i\in\I$ such that $R_{i}=\vide$. A network is \emph{trivially
unsatisfiable }when there exists distinct $x,y\in\E$ such that $N^{xy}$
is a trivially unsatisfiable relation. A network $N$ is said \emph{$\comp$-consistent},
if it is \emph{$\comp$}-closed and not trivially inconsistent. In
the literature, \emph{$\comp$}-consistency is often conflated with
\emph{path-consistency}, because for some formalisms they are equivalent~\cite{renz2005weak}.
A relation $R$ is $\conv$-consistent if it is closed under projection
and not trivially unsatisfiable. An algebraically closed network that
is not trivially unsatisfiable is said to be \emph{algebraically consistent}.

By restricting networks to some relation subsets $\S$, we get the
fundamental property: if the algebraic closure of a network over $\S$
is algebraically consistent, then this network is satisfiable. Such
subsets are \emph{algebraically tractable}: with an algebraically
tractable subset $S$, deciding the satisfiability of a network over
$S$ only requires to verify that its \textit{algebraic closure} is
not trivially inconsistent~\cite{cohen2026deciding}. A subset $\S\subseteq\A$
is a \emph{subclass} when it is closed under intersection, converse,
and composition (i.e. for all $R,R'\in\S$, we have $R\cap R'\in\S$,
$\inv R\in\S$, and $R\comp R'\in\S$).\emph{ }Subsets containing
all the basic relations ($\S$ such that $\Base\subseteq\S$) are
said \emph{basic}. We say that a subset $\S\subseteq\A$ is \emph{$\conv$-closed}
when for all $R\in\S$, $\conv\left(R\right)\in\S$.

\subsection{Multi-algebra of Multi-Scales}\label{subsec:Multi-algebra-of-Multi-Scales}

We now turn to multi-algebras for multi-scale qualitative reasoning.

For illustrative purposes, we present the multi-algebra of directional
point relations~\cite{cohen2026deciding}. These descriptions represent
multi-scale directions between points on the real line. Let $m$ be
the number of scales. The structure $\PA^{m}$ is the Cartesian product
of $\PA$, the point algebra whose basic relations are $<$, $=$,
and $>$. The $i$-th component of $\PA$ corresponds to the $i$-th
scale; thus, $R_{i}$ denotes the relation at scale $g_{i}$.

For example, the relation $\cquatre ={\mathord{\mathord{<}\cup\mathord{=}}}{\mathord{\mathord{<}\cup\mathord{=}}}<$
of $\PA^{4}$ describes a possible relation between two points at
four different scales (for example, countries, regions, meters, and
millimeters). This relation means that the two points lie within the
same country; the first point is not after the second at the scale
of regions and at the scale of meters; and the first point is strictly
before the second at the scale of millimeters.

The projections correspond to the upward conversions $\upconv$ and
the downward conversion $\downconv$. More precisely, for all $b\in\Base_{\PA}$,
we have $\conv_{i}^{j}b=\upconv b$ and $\conv_{j}^{i}b=\downconv b$
if the scale $g_{i}$ is finer than the scale $g_{j}$ (i.e. if $g_{i}\preceq g_{j})$.

The interpretation of this multi-algebra relation is defined as the
intersection of the interpretations of the relations defined at each
scale. Formally: for $R\in\PA^{m}$, $\I(R)=\bigcup_{j\in\J}\I_{j}(R_{j})$
with $\varphi_{j}(r)=\liste{(x,y)\in\mathbb{\U}^{2}}{(\repr_{j}\left(x\right),\repr_{j}\left(y\right))\in\I_{\PA}(r)}$,
$\repr_{k}\left(x\right)$ the representative of the point $x$ at
the scale $g_{k}$ and $\I_{\PA}(r)$ the interpretation function
of the point calculus (the classic qualitative formalism associated
with $\PA$).

Whereas the complexity of the satisfiability decision is polynomial
in the mono-scale $\PA$ framework, in the multi-scale framework the
decision problem is $\NP$-complete~\cite{cohen2017cadre}.

\section{Contribution}

We now present our contributions: the formalization of reasoning over
multi-scale mereological relations (Section~\ref{subsec:Multi-Scale-Mereological-Relatio});
the identification of formal properties entailing some of the hypotheses
of the tractability theorems in the multi-algebra framework (Section~\ref{subsec:Stronger-Properties-for});
the proof that these properties hold in the setting of multi-scale
mereological relations (Section~\ref{subsec:Properties-of-GRCC5});
and finally, the use of these results to identify tractable subclasses
in the context of multi-scale mereological relations (Section~\ref{subsec:Tractable-Subclasses-of}).

\subsection{Multi-Scale Mereological Relations}\label{subsec:Multi-Scale-Mereological-Relatio}

We now define reasoning on multi-scale mereological relations.

We carry out this formalization within the framework of multi-algebras.
As a result, the basic reasoning procedure is algebraic closure. In
the general setting, this closure allows constraints to be filtered,
and in the cases of interest---namely, algebraically tractable fragments---it
directly decides satisfiability in polynomial time.

We begin by defining the single-scale relations between sets of points
of $\mathcal{D}$, the spatial domain.
\begin{defn}
A scale $g$ is a partition of the set $\D$. Each element of $g$
is called a granule.

The representative of a point $p\in\mathcal{D}$ at scale $g$, denoted
$\repr\left(p\right)$, is the granule $e\in g$ such that $p\in e$.

The representative of a set of points $x\subseteq\mathcal{D}$ at
scale $g$, denoted $\repr\left(x\right)$, is the minimal set of
granules containing it: $\repr\left(x\right)=\liste{\repr\left(e\right)}{e\in x}$.

A relation r of $\RCCAF$ defined at scale $g$, denoted $r_{g}$,
between two sets of points of $\mathcal{D}$, denoted $x$ and $y$,
is the classical $\RCCAF$ relation between the two representatives
of the sets: $\contrainte x{r_{g}}y$ holds if and only if $\contrainte{\repr\left(x\right)}r{\repr\left(y\right)}$
holds.

For clarity, $\contrainte x{r_{g}}y$ is sometimes written as \textquotedblleft $\contrainte xry$
at scale $g$''.
\end{defn}

We now introduce the conversion operators in this context.

\begin{table}
\begin{centering}
\begin{tabular}{|c|c|c|}
\hline 
$b$ & $\upconv b$ & $\downconv b$\tabularnewline
\hline 
\hline 
$\dr$ & $\B$ & $\dr$\tabularnewline
\hline 
$\po$ & $\B\backslash\dr$ & $\dr\union\po$\tabularnewline
\hline 
$\pp$ & $\pp\union\eq$ & $\dr\union\po\cup\pp$\tabularnewline
\hline 
$\ppi$ & $\ppi\union\eq$ & $\dr\union\po\cup\ppi$\tabularnewline
\hline 
$\eq$ & $\eq$ & $\B$\tabularnewline
\hline 
\end{tabular}
\par\end{centering}
\caption{\foreignlanguage{french}{Upward $\protect\upconv$ and downward $\protect\downconv$ conversion
operators of $\protect\RCCF$ for general point set entities.}}\label{tab:Upward-and-downward-rcc5}
\end{table}

\begin{prop}
\label{prop:conversion_ascendante_descendante}Let $g_{1}$ and $g_{2}$
be two scales of $\D$ such that $g_{1}\prec g_{2}$, $x,x'$ two
subsets of $\D$, and $r\in\RCCF$.

If we have $\contrainte xr{x'}$ at the scale $g_{1}$ then we have
$\contrainte x{\upconv r}{x'}$ at the scale $g_{2}$.

If we have $\contrainte xr{x'}$ at the scale $g_{2}$ then we have
$\contrainte x{\downconv r}{x'}$ at the scale $g_{1}$.
\end{prop}

\begin{proof}
It is sufficient to verify this property for the basic relations of
$\RCCF$.

Suppose we have $\contrainte x{\dr}{x'}$ at the scale $g_{1}$. In
any case, we $\contrainte x{\B}{x'}$ at the scale $g_{2}$, i.e.
$\contrainte x{\upconv\dr}{x'}$ at the scale $g_{2}$.

Suppose we have $\contrainte x{\po}{x'}$ at the scale $g_{1}$. By
definition, there exists $p\in x$ and $p'\in x'$ such that $\repr_{1}\left(p\right)=\repr_{1}\left(p'\right)$.
Since $g_{1}\prec g_{2}$, we therefore have $\repr_{2}\left(p\right)=\repr_{2}\left(p'\right)$~\cite{cohen2017cadre}.
Thus, we do not have $\contrainte x{\dr}{x'}$ at the scale $g_{2}$.
Consequently, we have $\contrainte x{\upconv\po}{x'}$.

Suppose we have $\contrainte x{\pp}{x'}$ at the scale $g_{1}$. By
definition, for all $p\in x$, there exists $p'\in x'$ such that
$\repr_{1}\left(p\right)=\repr_{1}\left(p'\right)$. Since $g_{1}\prec g_{2}$,
we therefore have $\repr_{2}\left(p\right)=\repr_{2}\left(p'\right)$.
Thus, we have neither $\contrainte x{\dr}{x'}$ at the scale $g_{2}$,
nor $\contrainte x{\po}{x'}$ at the scale $g_{2}$, nor $\contrainte x{\ppi}{x'}$
at the scale $g_{2}$. Consequently, we have $\contrainte x{\upconv\pp}{x'}$.

The proof is analogous for the case $\contrainte x{\ppi}{x'}$ at
the scale $g_{1}$. 

Suppose we have $\contrainte x{\eq}{x'}$ at the scale $g_{1}$. By
definition, for all $p_{1}\in x$, there exists $p'_{1}\in x'$ such
that $\repr_{1}\left(p_{1}\right)=\repr_{1}\left(p'_{1}\right)$ and
for all $p'_{2}\in x'$, there exists $p_{2}\in x$ such that $\repr_{1}\left(p_{2}\right)=\repr_{1}\left(p'_{2}\right)$.
Since $g_{1}\prec g_{2}$, we therefore have $\repr_{2}\left(p_{1}\right)=\repr_{2}\left(p'_{1}\right)$
and $\repr_{2}\left(p_{2}\right)=\repr_{2}\left(p'_{2}\right)$. Consequently,
we have $\contrainte x{\eq}{x'}$ at the scale $g_{2}$, i.e. $\contrainte x{\upconv\eq}{x'}$
at the scale $g_{2}$.

The downward conversion $\downconv$ follows from the upward conversion
since it is the symmetric operator.
\end{proof}
\begin{rem}
Note that we place ourselves in the context where entities are sets
of points that are not necessarily regions in the sense of RCC theory.
As a result, the conversions in this setting do not coincide with
those obtained under the assumption that all regions are RCC regions.
More precisely, the conversions are less restrictive. For example,
when moving to a coarser scale, two disjoint sets of points may become
equal, whereas two RCC regions cannot become equal while remaining
regions. However, when moving to a coarser scale, two disjoint regions
may become arbitrary sets of points and, at that scale, may possibly
become equal. Thus, reasoning in the multi-scale context of RCC regions
requires considering both regions and sets of points, as well as the
relations between them. A similar situation also arises in the framework
of interval algebra~\cite{cohen2015algebra}. The framework developed
in this article, in addition to being useful for the strict setting
of sets of points, also constitutes a useful subframework of the general
context of regions and set of points.
\end{rem}

We write $\GRCCFA$ for the multi-algebra of multi-scale mereological
relations and $\GRCCF$ for the corresponding qualitative formalism,
which also specifies the domain and interpretation of the relations.
\begin{defn}
The multi-algebra $\GRCCFA$ associated with the set of scales $\G=\left\{ g_{i}\right\} _{i=0}^{m-1}$
is the Cartesian product $\RCCAF^{m}$ equipped with projection operators
satisfying the following properties: for all distinct $i,j\in\J$
, for all $b\in\Base$, $\conv_{i}^{j}b=\upconv b$ if $g_{i}\prec g_{j}$,
$\conv_{i}^{j}b=\downconv b$ if $g_{i}\succ g_{j}$, and $\conv_{i}^{j}b=\upconv\downconv b$
otherwise.
\end{defn}

\begin{rem}
For the multi-algebra framework to be applicable for identifying tractable
fragments, the semantics associated with the multi-algebra must satisfy
specific properties. In particular, the multi-algebra equipped with
its semantics must constitute a sequential formalism and, moreover,
be complete, that is, every algebraically closed scenario must be
satisfiable. Being complete is therefore a necessary but not sufficient
property for algebraic tractability. This property is even necessary
if one wishes to decide satisfiability in intractable cases using
algebraic closure. These properties depend on the set of entities
under consideration. For instance, if one considers RCC regions, completeness
does not hold, since the projections are not sufficiently restrictive.
These properties also depend on the precise nature of the scales.
There exists a very large number of possibilities that are relevant
from a practical perspective. We do not attempt to enumerate or study
them in this article. We should obtain completeness at least in the
context of arbitrary sets of sets of points and arbitrary sets of
scales. The results established in this article assume that we are
working within the context of a complete sequential formalism. In
summary, the paper results hold for any suitable choice of the set
of point sets and the set of scales.
\end{rem}

\begin{example}
We provide an example of network over $\GRCCF$ and we show its algebraic
closure. 

Consider two scales $g_{0}\prec g_{1}$ ($g_{0}$: finer scale ; $g_{1}$:
coaser scale). Consider $3$ point sets $x,y,z\subseteq\D$.

We construct the multi-scale network $N$ over $\GRCCF$ with:

$N^{xy}=(\pp,\;\B)$

$N^{yz}=(\pp,\;\B)$

$N^{xz}=(\B,\;\eq\cup\dr)$

$N_{0}$ corresponds to the scale $g_{0}$ and $N_{1}$ corresponds
to the scale $g_{1}$.

The algebraic closure iteratively applies the projection closure and
the composition closure.

Let $M=\conv N$ be the result of the first projection closure.
We have $M^{xy}=M^{yz}=(\pp,\;\pp\cup\eq)$ because $\upconv\pp=\pp\cup\eq$,
and $M^{xz}=(\B,\;\eq\cup\dr)$.

We now apply composition. For $xz$, the composition of the $xy$ and
$yz$ constraints yields $\pp$ at the fine scale and $\pp\cup\eq$
at the coarse scale. Intersecting with $M^{xz}$ gives $(\pp,\;\eq)$.

At the coarse scale, composing the updated $xz$ relation with the converse
of the $yz$ relation gives $\eq\comp(\ppi\cup\eq)=\ppi\cup\eq$.
Intersecting with the coarse $xy$ relation $\pp\cup\eq$ gives $\eq$.
Then composing the converse of the updated $xy$ relation with the
updated $xz$ relation gives $\eq\comp\eq=\eq$ at the coarse scale,
which also reduces the coarse $yz$ relation to $\eq$. The fine-scale
$xy$ and $yz$ relations remain $\pp$.

The calculation stops, as the network is now algebraically closed.
\end{example}

\subsection{Stronger Properties for Tractability}\label{subsec:Stronger-Properties-for}

Instead of attempting to verify directly the technical assumptions
of the multi-algebra tractability inheritance theorem, which are in
practice impossible to check by hand within a reasonable amount of
time, we introduce stronger structural properties that are straightforward
to verify, in particular, in the GRCC5 setting. These properties imply
the required hypotheses while remaining conceptually transparent and
practically usable. These properties may also prove useful in other
contexts and could have further implications for computational properties.

\begin{defn}
A subset of $\A$ is said to be implicative from $R\subseteq\A$ to
$R'\subseteq\A$, denoted $\Simpl R{R'}$, if it is defined by $\liste{\tilde{r}\in\A}{\bigwedge_{r\in R}\tilde{r}\inter r\neq\vide\implies\bigvee_{r'\in R'}r\text{\textquoteright}\subseteq\tilde{r}~}$.
Let $r,r'\in\A$. We denote by $\Simpl r{R'}$ the set $\Simpl{\left\{ r\right\} }{R'}$,
by $\Simpl R{r'}$ the set $\Simpl R{\left\{ r'\right\} }$, and by
$\Simpl r{r'}$ the set $\Simpl{\left\{ r\right\} }{\left\{ r'\right\} }$.
\end{defn}

\begin{defn}
A projection $\conv$ is said to be implicative from $r\in\A$ to
$R'\subseteq\A$ if for all $\tilde{b}\in\Base\backslash r$, $r\inter\conv\tilde{b}\neq\vide$
implies $\bigvee_{r'\in R'}r\lyxmathsym{\textquoteright}\subseteq\conv\tilde{b}$.
\end{defn}

\begin{prop}
\label{prop:implicatif_proj_clos}Let $R,R'\subseteq\A$. Let $\conv$
be an implicative projection from $r$ to $R'$ for all $r\in R$
satisfying for all $b\in\union R'$, $b\in\conv b$.

For all $\tilde{r}\in\Simpl R{R'}$, we have $\conv\tilde{r}\in\Simpl R{R'}$.
\end{prop}

\begin{proof}
Let $\tilde{r}\in S$, we show that $\conv\tilde{r}\in S$. We thus
must show that if $\bigwedge_{r\in R}\conv\tilde{r}\inter r\neq\vide$
then $\bigvee_{r'\in R'}r\text{\textquoteright}\subseteq\conv\tilde{r}$.
We suppose therefore that $\bigwedge_{r\in R}\conv\tilde{r}\inter r\neq\vide$.
Consequently, there exists $\left\{ \tilde{b_{r}}\right\} _{r\in R}$
such that for all $r\in R$, $\conv\tilde{b}_{r}\inter r\neq\vide$
and $\tilde{b_{r}}\in\tilde{r}$.

Let's further suppose that $\bigvee_{r\in R}r\inter~\tilde{r}=\vide$.
Let $\hat{r}$ denote the element of $R$ satisfying $\hat{r}\inter~\tilde{r}=\vide$.
We therefore have, for all $\tilde{b}\in\tilde{r}$, the property
$\tilde{b}\in\B\backslash\hat{r}$. In particular, we have $\tilde{b}_{\hat{r}}\in\B\backslash\hat{r}$.
But, $\conv\tilde{b}_{\hat{r}}\inter\hat{r}\neq\vide$. Thus, by hypothesis,
$\bigvee_{r'\in R'}r\lyxmathsym{\textquoteright}\subseteq\conv\tilde{b}_{r}$.
Consequently, $\bigvee_{r'\in R'}r\lyxmathsym{\textquoteright}\subseteq\conv\tilde{r}$.

Now suppose instead that\, $\bigwedge_{r\in R}r\inter\tilde{r}\neq\vide$.
Since $\tilde{r}\in\Simpl R{R'}$, we have $\bigvee_{r'\in R'}r\text{\textquoteright}\subseteq\tilde{r}$.
Since, by hypothesis, for all $b\in\union R'$, $b\in\conv b$, we
have $\bigvee_{r'\in R'}r\text{\textquoteright}\subseteq\conv\tilde{r}$.
\end{proof}
\begin{prop}
\label{prop:invariant_partiel_vers_basic_donne_stable}Let $\S$ be
a subset of a multi-algebra $\A$ such that for all distinct $i,j\in\J$,
for all $b\in\Base_{i}$ and all $b'\in\Base_{j}$, we have $b'\subseteq\conv_{i}^{j}b$
if and only if $b\subseteq\conv_{j}^{i}b'$.

Let $h$ be a function from $\S\backslash\left\{ \left(\vide,\ldots,\vide\right)\right\} $
to $\Base$ such that $h\left(r\right)\subseteq r$ for all $r\in\S$.

If for all distinct $i,j\in\J$, either for all $r\in\S_{i}$, $\conv_{i}^{j}h\left(r\right)=\conv_{i}^{j}r$
or for all $r\in\S_{j}$, $\conv_{j}^{i}h\left(r\right)=\conv_{j}^{i}r$
then $\S$ is \textsl{projection stable through $h$}, i.e. for all
$\conv$-consistent relation $R\in\S$ , $h\left(R\right)$ is $\conv$-consistent.
\end{prop}

\begin{proof}
We show that $\S$ is projection stable \textsl{through} $h$, that
is for all $\conv$-consistent relation $R\in\S$ , $h\left(R\right)$
is $\conv$-consistent.

Let $R\in\S$ be $\conv$-consistent, i.e. for all $j\in\J$, $R_{j}\neq\vide$
and for all distinct $i,j\in\J$, $R_{j}\subseteq\conv_{i}^{j}R_{i}$.
By definition of $h$, we have for all $j\in\J$, $h\left(R_{j}\right)\neq\vide$.
It remains to be shown that for all distinct $i,j\in\J$, $h\left(R_{j}\right)\subseteq\conv_{i}^{j}h\left(R_{i}\right)$.
Let $i,j\in\J$ be distinct. By hypothesis on $R$ and $h$, we have
$h\left(R_{j}\right)\subseteq R_{j}\subseteq\conv_{i}^{j}R_{i}$.
Moreover, by hypothesis, we have either for all $r\in\S_{i}$ $\conv_{i}^{j}h\left(r\right)=\conv_{i}^{j}r$
or for all $r\in\S_{j}$ $\conv_{j}^{i}h\left(r\right)=\conv_{j}^{i}r$.
Thus, either $h\left(R_{j}\right)\subseteq R_{j}\subseteq\conv_{i}^{j}R_{i}=\conv_{i}^{j}h\left(R_{i}\right)$
or $h\left(R_{i}\right)\subseteq R_{i}\subseteq\conv_{j}^{i}R_{j}=\conv_{j}^{i}h\left(R_{j}\right)$,
i.e. either $h\left(R_{j}\right)\subseteq\conv_{i}^{j}h\left(R_{i}\right)$
or $h\left(R_{i}\right)\subseteq\conv_{j}^{i}h\left(R_{j}\right)$.
Since $h\left(R\right)$ is basic and by the hypothesis on $\conv$,
if $h\left(R_{j}\right)\subseteq\conv_{i}^{j}h\left(R_{i}\right)$
then we have $h\left(R_{i}\right)\subseteq\conv_{j}^{i}h\left(R_{j}\right)$
and conversely. Thus, we have indeed for distinct $i,j\in\J$, $h\left(R_{j}\right)\subseteq\conv_{i}^{j}h\left(R_{i}\right)$.
By definition, $\S$ is projection stable \textsl{through} $h$.
\end{proof}

\subsection{Properties of $\protect\GRCCF$}\label{subsec:Properties-of-GRCC5}

We now show that the properties identified in the previous section
are satisfied in the context of multi-scale mereological relations.
They will allow us to identify tractable fragments in the next section.

\begin{lem}
\label{lem:upconv_H5_proj_implicative}We have the following properties:
\begin{itemize}
\item $\upconv$ is an implicative projection from $\pp$ to $\po$,
\item $\upconv$ is an implicative projection from $\ppi$ to $\po$.
\item $\downconv$ is an implicative projection from $\pp$ to $\po$,
\item $\downconv$ is an implicative projection from $\ppi$ to $\po$.
\end{itemize}
\end{lem}

\begin{proof}
We prove the first property, namely that $\upconv$ is implicative
f from $\pp$ to $\po$, i.e. that for all $\tilde{b}\in\Base\backslash\pp$,
$\pp\subseteq\upconv\tilde{b}$ implies $\po\subseteq\upconv\tilde{b}$.
The basic relations $\tilde{b}$ different from $\pp$ satisfying
$\pp\in\upconv\tilde{b}$ are $\dr$ and $\po$ (Proposition~\ref{prop:conversion_ascendante_descendante}
and Table~\ref{tab:Upward-and-downward-rcc5}). In these cases, we
indeed have $\po\in\upconv\dr$ and $\po\in\upconv\po$ (Proposition~\ref{prop:conversion_ascendante_descendante}
and Table~\ref{tab:Upward-and-downward-rcc5}).

The proof of the second property is analogous.

We show the third property. We thus show the implicative property
for $\downconv$ from $\pp$ to $\po$, i.e. that for all $\tilde{b}\in\Base\backslash\pp$,
$\pp\subseteq\downconv\tilde{b}$ implies $\po\subseteq\downconv\tilde{b}$.
The only basic relation $\tilde{b}$ different from $\pp$ satisfying
$\pp\in\downconv\tilde{b}$ is $\eq$ (Proposition~\ref{prop:conversion_ascendante_descendante}
and Table~\ref{tab:Upward-and-downward-rcc5}). In this case, we
indeed have $\po\in\downconv\eq$ (Proposition~\ref{prop:conversion_ascendante_descendante}
and Table~\ref{tab:Upward-and-downward-rcc5}).

The proof of the fourth property is analogous.
\end{proof}
\begin{prop}
\label{prop:rcc5_conv_clos}Let $r\in\HF$. We have the following
properties:
\begin{itemize}
\item $\upconv r\in\HF$.
\item $\downconv r\in\HF$.
\end{itemize}
\end{prop}

\begin{proof}
We prove that $\upconv r\in\HF$. We apply the property~\ref{prop:implicatif_proj_clos}.
Its hypotheses are indeed satisfied:
\begin{itemize}
\item $\HF=\Simpl{\left\{ \pp,\ppi\right\} }{\po}$ ($R=\left\{ \pp,\ppi\right\} $
and $R'=\left\{ \po\right\} $),
\item for all $b\in\Base$, $b\in\upconv b$ (Proposition~\ref{prop:conversion_ascendante_descendante}
and Table~\ref{tab:Upward-and-downward-rcc5}),
\item $\upconv$ is an implicative projection from $r$ to $\po$ for all
$r\in\left\{ \pp,\ppi\right\} $ (Lemma~\ref{lem:upconv_H5_proj_implicative}).
\end{itemize}
The proof of $\downconv r\in\HF$ is analogous.
\end{proof}
\begin{prop}
\label{prop:H5-invariant}Let $r\in\HF$. We have the following properties:
\begin{itemize}
\item $\upconv r=\upconv h_{\HF}\left(r\right)$.
\item $h_{\HF}\left(\downconv r\right)\subseteq\downconv h_{\HF}\left(r\right)$,
\item $\upconv\downconv r=\upconv\downconv h_{\HF}\left(r\right)$.
\end{itemize}
\end{prop}

\begin{proof}
Let $r\in\HF$, (see Section~\ref{subsec:RCC5} for the definition
of $\HF$ and $h_{\HF}$). 

We show that $\upconv r=\upconv h_{\HF}\left(r\right)$.
\begin{itemize}
\item If $\dr\in r$ then $h_{\HF}\left(r\right)=\dr$, and we have $\upconv r=\B=\upconv h_{\HF}\left(r\right)$.
\item Otherwise, if\,\ldots{} $\po\in r$ then $h_{\HF}\left(r\right)=\po$,
and we have $\upconv r=\B\backslash\dr=\upconv h_{\HF}\left(r\right)$.
\item Otherwise, if\,\ldots{} $\pp\in r$ then $\ppi\notin r$ and therefore
$h_{\HF}\left(r\right)=\pp$, and we have $\upconv r=\pp\cup\eq=\upconv h_{\HF}\left(r\right)$.
\item Otherwise, if\,\ldots{} $\ppi\in r$ then $h_{\HF}\left(r\right)=\ppi$,
and we have $\upconv r=\ppi\cup\eq=\upconv h_{\HF}\left(r\right)$.
\item Otherwise, if\,\ldots{} $\eq\in r$ then $h_{\HF}\left(r\right)=\eq$,
and we have $\upconv r=\eq=\upconv h_{\HF}\left(r\right)$.
\end{itemize}
We show that $h_{\HF}\left(\downconv r\right)\subseteq\downconv h_{\HF}\left(r\right)$.
For all $r'\in\RCCF$, we have $\dr\subseteq\downconv r'$ (Proposition~\ref{prop:conversion_ascendante_descendante}
and Table~\ref{tab:Upward-and-downward-rcc5}). Therefore $h_{\HF}\left(\downconv r\right)=\dr$
(definition of $h_{\HF}$) and $\dr\subseteq\downconv h_{\HF}\left(r\right)$.

We show that $\upconv\downconv r=\upconv\downconv h_{\HF}\left(r\right)$.
On the one hand, we have , $\upconv r=\upconv h_{\HF}\left(r\right)$.
Since $\downconv r\in\HF$ (Proposition~\ref{prop:rcc5_conv_clos}),
$\upconv\downconv r=\upconv h_{\HF}\left(\downconv r\right)$. However,
$h_{\HF}\left(\downconv r\right)\subseteq\downconv h_{\HF}\left(r\right)$.
Therefore, $\upconv h_{\HF}\left(\downconv r\right)\subseteq\upconv\downconv h_{\HF}\left(r\right)$
and thus $\upconv\downconv r\subseteq\upconv\downconv h_{\HF}\left(r\right)$.
On the other hand, by definition of $h_{\HF}$, $h_{\HF}\left(r\right)\subseteq r$
and thus $\upconv\downconv h_{\HF}\left(r\right)\subseteq\upconv\downconv r$.
In conclusion, $\upconv\downconv h_{\HF}\left(r\right)=\upconv\downconv r$.
\end{proof}

\subsection{Tractable Subclasses of $\protect\GRCCF$}\label{subsec:Tractable-Subclasses-of}

We now identify a tractable subclass containing all basic relations
by applying the tractability theorems of the multi-algebra framework,
relying on the stronger properties established in the previous sections.
This subclass, namely $\HF$, is maximal for tractability in the multi-scale
setting, since it is maximal in the mono-scale context~\cite{jonsson1997research}.
\begin{thm}
Let $\GRCCF=\left(\GRCCFA,\U_{\RCCF},\varphi\right)$ be a complete
sequential formalism.

The basic subclass $\HF^{m}$ is algebraically tractable.
\end{thm}

\begin{proof}
We prove this result by applying the multi-algebra inheritance theorem.
The result follows from the fact that refinement of $\HF$ preserves
the properties of being closed under composition and under projection
for the projections, as shown in the previous section.

We apply the weakened inheritance theorem~\cite{cohen2026deciding}.
Its hypotheses are satisfied:
\begin{itemize}
\item $\HF$ is a subclass~\cite{renz1999maximal},
\item $\HF$ is composition stable through $h_{\HF}$~\cite{renz1999maximal},
\item for all distinct $i,j\in\J$:
\begin{itemize}
\item $\HF\times\HF$ is projection stable through $\left(h_{\HF},h_{\HF}\right)$
by Proposition~\ref{prop:invariant_partiel_vers_basic_donne_stable}:
\begin{itemize}
\item the conversion operators are reciprocal: $b\in\upconv b'$ if and
only if $b'\in\downconv b$ for all $b,b'\in\Base_{\RCCF}$ (Proposition~\ref{prop:conversion_ascendante_descendante}
and Table~\ref{tab:Upward-and-downward-rcc5}),
\item for all distinct $i,j\in\J$, either for all $r\in\HF$, $\conv_{i}^{j}h_{\HF}\left(r\right)=\conv_{i}^{j}r$
or for all $r\in\HF$, $\conv_{j}^{i}h_{\HF}\left(r\right)=\conv_{j}^{i}r$.
Indeed, if $g_{i}\prec g_{j}$ then $\conv_{i}^{j}h_{\HF}\left(r\right)=\upconv h_{\HF}\left(r\right)=\upconv r=\conv_{i}^{j}r$
and if neither $g_{i}\prec g_{j}$ nor $g_{i}\succ g_{j}$, then $\conv_{i}^{j}h_{\HF}\left(r\right)=\upconv\downconv h_{\HF}\left(r\right)=\upconv\downconv r=\conv_{i}^{j}r$
(by definition and Proposition~\ref{prop:H5-invariant}).
\end{itemize}
\item for all $r\in\HF$, we have $\conv_{i}^{j}r=\upconv r\in\HF$ if $g_{i}\prec g_{j}$
and $\conv_{i}^{j}r=\downconv r\in\HF$ if $g_{i}\succ g_{j}$ by
Proposition~\ref{prop:rcc5_conv_clos}. In addition and therefore,
$\conv_{i}^{j}r=\upconv\downconv r\in\HF$ if neither $g_{i}\succ g_{j}$
nor $g_{i}\prec g_{j}$.
\end{itemize}
\item $\Base$ is algebraically tractable. This follows directly from the
hypothesis that $\GRCCF$ is complete. We now justify this claim.
Let $S$ be an algebraically consistent network over $\Base$. Then
$S$ is satisfiable. Indeed, $\GRCCF$ is complete, i.e. any algebraically
consistent network over $\Base$ is satisfiable.
\end{itemize}
\end{proof}
Hence, algebraic closure decides satisfiability of multi-scale RCC5
networks over $\HF^{m}$ in polynomial time
$\mathcal{O}(mn^{3}+m^{2}n^{2})$ for $n$ variables and $m$ scales.

\section{Conclusion}

We formalized reasoning about multi-scale mereological relations within
the framework of multi-algebras. The satisfiability decision procedure
is therefore that of the multi-algebra framework, namely algebraic
closure.

We then contributed to the formal theory of multi-algebras by identifying
properties that make it possible to apply the tractability theorems
of this framework. These properties are stronger than the assumptions
required by the general tractability theorems, but they are straightforward
to verify. We subsequently proved that they are satisfied in the setting
of multi-scale mereological relations. 

Building on these results, we identified and proved tractability of
the satisfiability problem for the unique maximal tractable fragment
containing all basic relations of multi-scale mereological reasoning.
More precisely, the maximal tractable fragment of $\RCCF$ containing
all basic relations remains polynomial-time decidable in the multi-scale
setting. This contrasts with the point algebra, which becomes NP-complete
when multiple scales that are not totally ordered are considered~\cite{cohen2017cadre}.

Future work includes studying different systems of spatial scales
in order to determine which ones are complete in this setting, as
well as extending this analysis to joint reasoning about regions and
point sets, since regions may become sets of points when changing
scales.

\bibliographystyle{plain}
\bibliography{biblio_fq}

\end{document}